%% file: main.tex
\pdfoutput=1
\documentclass{article}

\PassOptionsToPackage{numbers, compress}{natbib}
\usepackage[preprint]{neurips_2026}
\makeatletter
\renewenvironment{table}{\@float{table}}{\end@float}
\makeatother

\usepackage[utf8]{inputenc}
\usepackage[T1]{fontenc}
\usepackage[hyphens]{url}
\usepackage{hyperref}
\hypersetup{hidelinks}
\usepackage{booktabs}
\usepackage{multirow}
\usepackage{amsmath}
\usepackage{amsfonts}
\usepackage{nicefrac}
\usepackage{microtype}
\usepackage[table]{xcolor}
\usepackage{graphicx}
\usepackage{capt-of}
\usepackage{tikz}
\usetikzlibrary{arrows.meta,positioning}

\definecolor{cText}{HTML}{1D1A14}
\definecolor{cAccent}{HTML}{B4471F}
\definecolor{cBlue}{HTML}{4C72B0}
\definecolor{cGreen}{HTML}{1F4A3A}
\definecolor{cBest}{HTML}{FCE4D6}
\newcommand{\best}[1]{\cellcolor{cBest}\textbf{#1}}

\title{Can LLMs Plan Without PDDL Post-Training?}

\author{
  Augusto B.\ Corr\^ea\\
  University of Oxford\\
  United Kingdom
  \And
  Alexander Tuisov\\
  Independent
  \AND
  Alexander Shleyfman\\
  Bar-Ilan University\\
  Israel
  \And
  Andr\'e G.\ Pereira\\
  Federal University of Rio Grande do Sul\\
  Brazil
}

\begin{document}

\maketitle

\begin{abstract}
In the last few years, large language models (LLMs) have improved their capabilities in
PDDL planning.
The main driver of this improvement is the so-called post-training of reasoning
models: LLMs trained with chain-of-thought supervision and reinforcement
learning as a later stage of their training.
Previous work has often suggested that these improvements come from memorization
or heavy exposure to PDDL tasks during training.
However, very little is actually known about what is needed to improve the PDDL
capabilities of such models. Proprietary training corpora leave open whether
exposure to PDDL benchmarks or PDDL-specific post-training is necessary for
these gains.
So a crucial question remains: how much PDDL-specific training does a model need during post-training to improve in classical planning?
In this paper, we use open training pipelines to test this question directly on
unmodified benchmarks. We audit the public training corpora of the Olmo~3 family
across base training and post-training and evaluate every post-training stage on
the IPC 2023 Learning Track training tasks. We found no match for any of the
tested IPC tasks in the audited data. Only two post-training prompts contained
PDDL, both during preference tuning, and neither was about solving these
problems. Across three runs on 977 tasks, a 7B reasoning model solved 21.9\% on
average, compared with 0.0\% for the base model (before any post-training) and
0.4\% for the direct-answer post-trained (i.e., without chain-of-thought)
model. We observed a similar result for its larger 32B version, rising from
0.6\% to 49.4\%. This shows that LLMs can have significant improvements in
planning performance without PDDL-specific post-training.
\end{abstract}

\input{introduction}
\input{pipeline-audit}
\input{emergence}
\input{exposure-failures}
\input{conclusion}

\bibliographystyle{plainnat}
\bibliography{abbrv-short,literatur,additional,crossref-short}

\clearpage
\appendix

\input{appendix-setup}
\input{appendix-tables}

\end{document}

%% file: introduction.tex
\section{Introduction}

Reasoning language models trained with chain-of-thought (CoT) supervision \citep{wei-et-al-neurips2022} and reinforcement learning with verifiable rewards (RLVR) solve a growing share of classical planning benchmarks specified in the Planning Domain Definition Language (PDDL) \citep{mcdermott-et-al-tr1998,haslum-et-al-2019,valmeekam-et-al-arxiv2024,deepseek-ai-arxiv2025,correa-et-al-arxiv2025}, far exceeding earlier chat-tuned models \citep{valmeekam-et-al-neurips2023,kambhampati-et-al-icml2024,kambhampati-arxiv2024}.

A central concern in evaluating these gains is exposure to planning benchmarks and planning training data. \citet{katz-et-al-arxiv2025} warn that public PDDL benchmarks cannot rule out contamination, citing prefix-completion probes on GPT-4 \citep{hu-et-al-arxiv2025}, while \citet{katz-et-al-blog2026} ask whether LLMs solving benchmarks rely on procedures absorbed during training. Similarly, \citet{valmeekam-et-al-arxiv2024b} suggest that reasoning models may depend on large synthetic training sets generated with external planners, and \citet{kambhampati-et-al-arxiv2025} argue that post-training RL compiles search traces into retrieval. Other work explicitly fine-tunes language models on PDDL plans or planner search traces to elicit planning behavior \citep{pallagani-et-al-arxiv2022,lehnert-et-al-arxiv2024,verma-et-al-arxiv2025}.

Because frontier developers keep their training corpora and intermediate checkpoints private, prior work could probe benchmark contamination only indirectly, by generating fresh instances, obfuscating predicate and action names, or introducing unreleased domains \citep{valmeekam-et-al-neurips2023datasets,valmeekam-et-al-arxiv2024,bohnet-et-al-arxiv2024,stein-et-al-icaps2025,correa-et-al-neurips2025,correa-et-al-arxiv2025,stein-et-al-icaps2026}. Those studies test whether planning skill survives distribution shift, yet they cannot check whether standard benchmarks or PDDL data entered the training set.

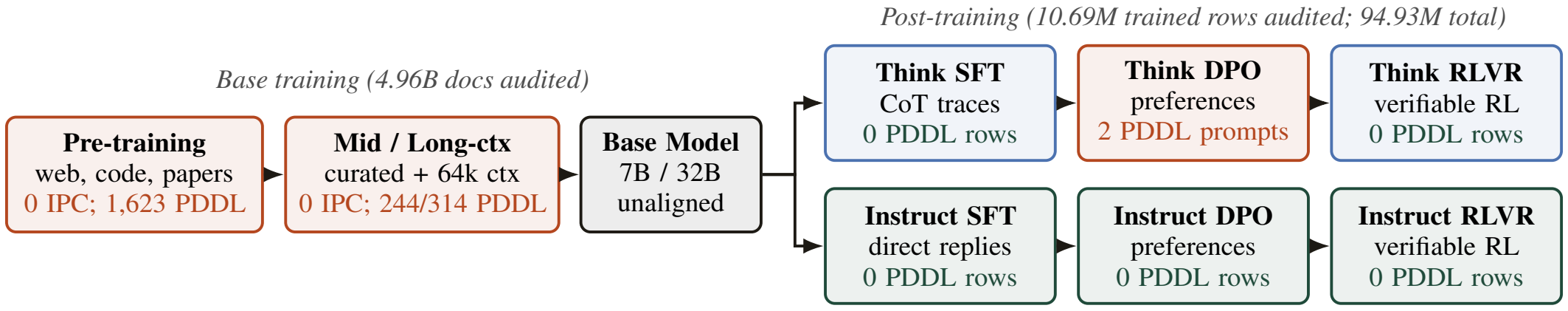
\begin{figure}[t]
\centering
\resizebox{\textwidth}{!}{%
\begin{tikzpicture}[
  box/.style={draw=cText, line width=0.75pt, rounded corners=2.5pt, fill=white,
              align=center, inner sep=3.5pt, font=\scriptsize, minimum height=1.06cm},
  hit/.style={box, draw=cAccent, fill=cAccent!8},
  think/.style={box, draw=cBlue, fill=cBlue!8},
  instr/.style={box, draw=cGreen, fill=cGreen!8},
  basebox/.style={box, draw=cText, fill=black!7},
  ar/.style={-{Latex[length=1.9mm]}, line width=0.75pt, draw=cText},
  lbl/.style={font=\scriptsize\itshape, text=black!70}
]
\node[hit, text width=2.12cm] (pre) at (0,0)
  {\textbf{Pre-training}\\web, code, papers\\{\color{cAccent}0 IPC; 1,623 PDDL}};
\node[hit, text width=2.28cm] (mid) at (2.66,0)
  {\textbf{Mid / Long-ctx}\\curated + 64k ctx\\{\color{cAccent}0 IPC; 244/314 PDDL}};
\node[basebox, text width=1.42cm] (base) at (4.96,0)
  {\textbf{Base Model}\\7B / 32B\\unaligned};

\node[think, text width=1.88cm] (tsft) at (7.45,0.66)
  {\textbf{Think SFT}\\CoT traces\\{\color{cGreen}0 PDDL rows}};
\node[hit, text width=1.88cm] (tdpo) at (9.79,0.66)
  {\textbf{Think DPO}\\preferences\\{\color{cAccent}2 PDDL prompts}};
\node[think, text width=1.88cm] (trl) at (12.13,0.66)
  {\textbf{Think RLVR}\\verifiable RL\\{\color{cGreen}0 PDDL rows}};

\node[instr, text width=1.88cm] (isft) at (7.45,-0.66)
  {\textbf{Instruct SFT}\\direct replies\\{\color{cGreen}0 PDDL rows}};
\node[instr, text width=1.88cm] (idpo) at (9.79,-0.66)
  {\textbf{Instruct DPO}\\preferences\\{\color{cGreen}0 PDDL rows}};
\node[instr, text width=1.88cm] (irl) at (12.13,-0.66)
  {\textbf{Instruct RLVR}\\verifiable RL\\{\color{cGreen}0 PDDL rows}};

\draw[ar] (pre) -- (mid);
\draw[ar] (mid) -- (base);
\draw[ar] (base.east) -- ++(0.30,0) |- (tsft.west);
\draw[ar] (base.east) -- ++(0.30,0) |- (isft.west);
\draw[ar] (tsft) -- (tdpo);
\draw[ar] (tdpo) -- (trl);
\draw[ar] (isft) -- (idpo);
\draw[ar] (idpo) -- (irl);

\node[lbl] at (2.48, 0.86) {Base training (4.96B docs audited)};
\node[lbl] at (9.79, 1.44) {Post-training (10.69M trained rows audited; 94.93M total)};
\end{tikzpicture}%
}
\caption{Modern LLM training pipeline exemplified by Olmo~3, with exhaustive audit counts (Table~\ref{tab:corpus}). Orange borders mark stages with PDDL syntax. Every stage has 0 IPC 2023 tasks, with 1,623 unique PDDL documents in 7B pre-training, 244 (7B) and 314 (32B) in mid/long-context, and only 2 non-benchmark prompts in Think DPO (see text). We evaluate 7B (base, Think, Instruct) and 32B (base, Think with Olmo~3.1 RLVR).}
\label{fig:pipeline}
\end{figure}

When every training corpus and post-training checkpoint is public, we can check directly whether standard IPC benchmarks or PDDL data ever entered training. Our research question is therefore quite specific: \emph{is exposure to classical planning benchmarks necessary to explain the PDDL planning capabilities observed after reasoning post-training?} We leave unseen problems and the transfer of outside sources (like teacher traces or language puzzles) out of our scope, focusing purely on standard PDDL benchmarks and PDDL training data.

Using Olmo~3 7B and Olmo~3.1 32B \citep{team-olmo-arxiv2025} as an open model
family, we first audit the public base and post-training corpora for benchmark
contamination and PDDL content. We then evaluate every post-training stage on
tasks of the IPC 2023 Learning Track \citep{taitler-et-al-aimag2024} across two
scales and both reasoning and non-reasoning pipelines. Finally, we compare
per-domain coverage against pre-training domain mentions and inspect why
remaining attempts fail.

Our results show that post-training can improve the planning performance of LLMs
significantly even with virtually no PDDL data during post-training. In our experiments,
Olmo~3 7B post-trained with CoT (\emph{Think}) solved 21.9\% on average, while its base model (before any
post-training) solved 0.0\%. Moreover, its version post-trained \emph{without}
CoT (\emph{Instruct}) solved only 0.4\%, suggesting that reasoning post-training is key for
planning performance. For the larger Olmo~3.1 32B (\emph{Think}), post-training increased its
percentage of solved problems from 0.6\% to 49.4\%.

%% file: pipeline-audit.tex
\section{Training Pipeline and Corpus Audit}

Modern reasoning models are built in sequential stages (Figure~\ref{fig:pipeline}). \emph{Pre-training} trains a transformer~\cite{vaswani-et-al-nips2017} from random weights by next-token prediction over trillions of tokens of web text, source code, and scientific papers. This stage builds broad language, syntax, and world knowledge, yet the resulting model learns only to continue text rather than to follow instructions or produce structured answers.

\emph{Mid-training} and \emph{long-context extension} continue next-token prediction on smaller, curated mixes of math, code, and reasoning data while annealing the learning rate and extending the context window (to 64k tokens in Olmo~3). Together, these stages yield a \emph{base model} that has absorbed the training corpus and can read long inputs, such as full PDDL domain and task files, while still lacking instruction tuning.

\emph{Post-training} turns a base model into an assistant or reasoning model through three stages. \emph{Supervised fine-tuning (SFT)} trains on prompt--response demonstrations to teach formatting, instruction following, and, for reasoning models, multi-step chain-of-thought (CoT) traces. \emph{Direct preference optimization (DPO)} \citep{rafailov-et-al-neurips2023} trains on pairs of preferred and rejected responses to the same prompt, steering style, conciseness, and reliability. Finally, \emph{reinforcement learning with verifiable rewards (RLVR)} \citep{lambert-et-al-arxiv2024} samples responses to prompts with automated checkers (such as math answers, code unit tests, or formatting rules) and updates the model to favor verified solutions.

This shift toward RL post-training aligns closely with recent gains in classical planning. Earlier chat-tuned LLMs trained mainly with SFT and human preference feedback \citep{ouyang-et-al-neurips2022} rarely produced valid PDDL plans \citep{valmeekam-et-al-neurips2023,kambhampati-et-al-icml2024}. Strong planning performance began to appear only with reasoning models trained through CoT supervision and RLVR \citep{valmeekam-et-al-arxiv2024,deepseek-ai-arxiv2025,correa-et-al-arxiv2025}, raising the question of whether those gains depend on PDDL data during post-training.

Here, we use Olmo~3 \citep{team-olmo-arxiv2025}, an open model family that releases its base-training corpora, post-training datasets, and checkpoints after every stage (Base, SFT, DPO, and RLVR). Starting from the same base weights, post-training splits into two parallel branches that share the same three stages (SFT, DPO, and RLVR): \emph{Instruct} models are trained to produce direct answers without intermediate reasoning, whereas \emph{Think} models are trained to generate explicit CoT traces before outputting a final answer. Comparing both branches from identical base weights lets us contrast reasoning post-training against direct-answer instruction tuning.

\subsection{Corpus Audit}

\begin{table}[t]
\centering
\small
\setlength{\tabcolsep}{6.0pt}
\begin{tabular}{@{}lrrrrr@{}}
\toprule
Stage & Audited & Tasks & Dom. & Act. & PDDL \\
\midrule
Mid-train (7B) & 281.1M & 0 & 0 & 0 & 163 \\
Long-ctx (7B) & 69.5M & 0 & 0 & 0 & 81 \\
\midrule
Mid-train (32B) & 421.6M & 0 & 0 & \multirow{2}{*}{3} & 179 \\
Long-ctx (32B) & 141.5M & 0 & 0 & & 140 \\
\midrule
Post-train SFT & 9.61M  & 0 & 0 & 0 & 0 \\
Post-train DPO & 610k  & 0 & 0 & 0 & 2 \\
Post-train RL & 474k  & 0 & 0 & 0 & 0 \\
\bottomrule
\end{tabular}
\caption{Audit of training datasets for Olmo~3. Columns count unique matching
  documents/prompts for all IPC 2023 tasks (\emph{Tasks}), domain files
  (\emph{Dom.}), action schemas (\emph{Act.}; 3 unique across 32B mid+long). The
  \emph{PDDL} column counts occurrences of \emph{any} real PDDL syntax (false
  positives removed). Scanning all 25 released post-training datasets (94.93M
  rows) yields 0 benchmark matches.}
\label{tab:corpus}
\end{table}

\begin{figure}[t]
\centering
\includegraphics[width=\textwidth]{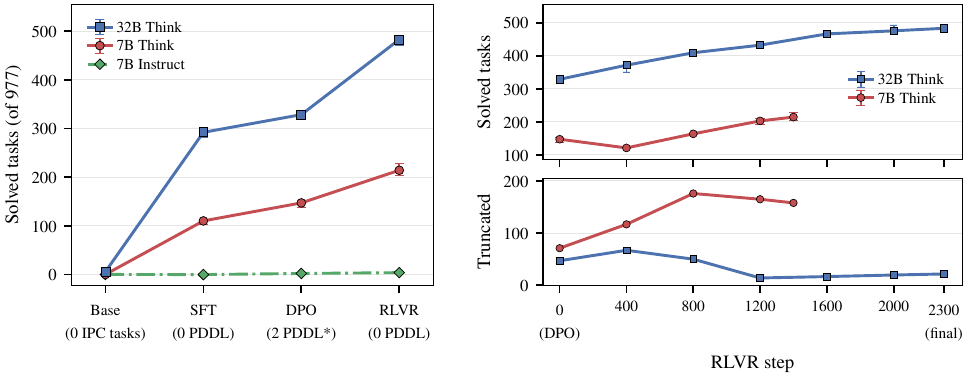}
\caption{Zero-shot coverage on all 977 IPC 2023 tasks across general post-training stages (three runs per model). Left: avg@3 with min--max range for 32B Think, 7B Think, and 7B Instruct; \textsuperscript{*}2 non-benchmark Think DPO prompts (Instruct DPO has 0). Right: RLVR solved tasks (avg@3 with min--max range, top) and mean 32k truncations (bottom).}
\label{fig:stages-rl}
\end{figure}

We ran the same exhaustive audit across all mid-training and long-context files
at both scales (350.6M documents at 7B; 563.1M at 32B), all 10.69M trained
post-training rows (plus all 25 released post-training datasets, 94.93M rows),
and the 7B pre-training corpus (4.04B documents; Table~\ref{tab:corpus}). After
deterministic case and whitespace normalization, we checked verbatim containment
of all 1,877 IPC 2023 Learning Track tasks, all 10 domain files, and all 46
action schemas, while scanning every document and row for structural PDDL syntax
markers and removing non-PDDL false positives (Appendix~\ref{app:setup}).

Table~\ref{tab:corpus} summarizes the counts. Not a single IPC 2023 training or
test task appears in any audited corpus at either scale. Across mid-training and
long-context, neither 7B nor 32B contains any IPC 2023 domain files. Olmo~3 7B
has zero action matches and 32B has only 3 documents quoting generic textbook
actions. General PDDL syntax appears in 163 mid-training and 81
long-context documents at 7B and 179 and 140 documents at 32B (none from IPC
2023).

Across post-training at both scales, SFT and RL contain zero PDDL rows, and
Think DPO contains only two non-benchmark PDDL prompts, neither asking for a
plan: an old ShareGPT request quoting a partial Blocksworld domain and asking
``\emph{Can you give the corresponding domain and problem files in PDDL,
according to my previous example?}'', and a Spanish syntax question asking
``\emph{en pddl qu\'e hace el siguiente comando:} \texttt{(not(tren\_completo
?tren))}'' (whose chosen response even places a negated atom in \texttt{:init},
which is a slightly unusual PDDL construct).


Our audit rules out verbatim IPC 2023 contamination across mid-training,
long-context, and post-training at both scales (as well as 7B pre-training), and
rules out PDDL-specific SFT or RLVR. (Although, it cannot rule out paraphrased
or isomorphic benchmark copies.) Our study targets PDDL planning benchmarks and
PDDL training data per se. Tracing whether the observed gains transfer from
indirect non-PDDL sources (such as incidental prose or Lisp syntax,
teacher-model traces, or language puzzles in post-training like Tower of Hanoi,
occasional Sokoban, and Zebra or sorting puzzles) falls outside our scope.

%% file: emergence.tex
\section{Emergence Across Post-Training Stages}

We evaluate planning performance on all 977 training tasks of the ten IPC 2023
Learning Track domains (89 to 99 per domain) \citep{taitler-et-al-aimag2024},
whose sizes avoid a zero floor. We evaluate every model and checkpoint three
times each. At 7B, we evaluate its Base model, Think (SFT, DPO, and RLVR), and Instruct
(SFT, DPO, and RLVR). At 32B, we evaluate Base and Think (SFT, DPO, and RLVR).
We also evaluate intermediate RLVR checkpoints in intervals of 400 steps. We report the mean number of tasks solved per run
(\emph{avg@3}), the range across runs, and distinct tasks solved at least once
(\emph{pass@3}). Runs use vLLM \citep{kwon-et-al-sosp2023} (temperature 0.6,
top-$p$ 0.95, 32,768 completion tokens) and VAL \citep{howey-et-al-ictai2004}
after schema checks. Completions exhausting 32,768 tokens count as
\emph{truncated}, and none of the truncated Think runs solve a task
(Appendix~\ref{app:setup}).

Figure~\ref{fig:stages-rl} (left) tracks coverage across every stage at 7B and
32B. We first compare non-reasoning post-training against reasoning
post-training from the same base weights. Starting from the same 7B base weights (which fail to
follow the prompt and solve 0.3 avg@3), the Instruct pipeline solves at most 4.0
tasks on average (0.4\%, 11 pass@3) after SFT, DPO, and RLVR, generating short
replies of 1.7k to 2.5k tokens. From the same base weights, using non-PDDL
reasoning post-training data (math, code, instruction following, and chat), Think
reaches 110.3 avg@3 after SFT, 147.3 after DPO, and 214.3 after RLVR (21.9\%
avg@3; 34.8\% pass@3). So reasoning post-training with CoT traces yields
substantial gains, while direct-answer tuning produces brief replies that rarely
form valid plans~\cite{mozer-et-al-arxiv2026}.

We observe the largest increase in coverage after SFT, from 0.3 to 110.3 solved
tasks at 7B and from 6.0 to 292.3 at 32B. While the base models often simply echo the
prompt or exhaust the token budget (627.7 truncations per run at 32B), the SFT
models produce structured multi-step answers. DPO adds a modest coverage gain
(+37 at 7B and +36 at 32B) while sharply compressing traces: 32k truncation
drops by more than half at 32B (from 102.7 to 47.0) and by more than two thirds
at 7B (from 234.7 to 71.0). Finally, RLVR drives large further gains with zero
PDDL prompts (Figure~\ref{fig:stages-rl}, right), adding +67 tasks at 7B and +154 tasks at 32B, where final coverage
reaches 483.0 avg@3 (49.4\%) and 622 pass@3 (63.7\%). PDDL planning coverage
achieved without PDDL post-training thus scales strongly with model capacity.

%% file: exposure-failures.tex
\section{Corpus Exposure, Domain Structure, and Failure Modes}

\begin{figure}[t]
\centering
\begin{minipage}[t]{0.47\textwidth}
\centering
\vspace{0pt}
\includegraphics[width=\linewidth]{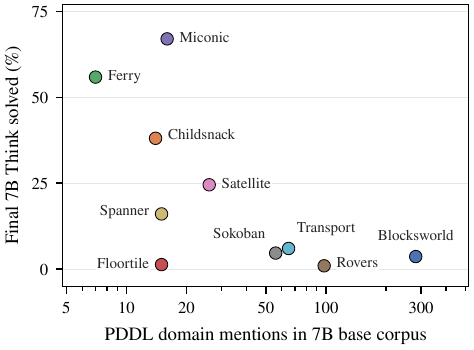}
\caption{Pre-training PDDL mentions in the 7B base corpus (log scale) against final 7B Think solved rate (\% avg@3).}
\label{fig:exposure}
\end{minipage}\hfill
\begin{minipage}[t]{0.50\textwidth}
\centering
\vspace{0pt}
\footnotesize
\setlength{\tabcolsep}{2.6pt}
\begin{tabular}{@{}lrrrrrrr@{}}
\toprule
 & & \multicolumn{3}{c}{7B Think (\%)} & \multicolumn{3}{c}{32B Think (\%)} \\
\cmidrule(lr){3-5} \cmidrule(lr){6-8}
Domain & Hits & SFT & DPO & RL & SFT & DPO & RL \\
\midrule
Blocksworld & 282 & 1.7 & \best{3.7} & \best{3.7} & 16.5 & 26.3 & \best{37.0} \\
Childsnack & 14 & 16.0 & 34.0 & \best{38.1} & 59.2 & 47.6 & \best{82.3} \\
Ferry & 7 & 30.3 & 22.6 & \best{55.9} & 63.6 & 71.7 & \best{93.6} \\
Floortile & 15 & \best{1.4} & 0.3 & \best{1.4} & 2.4 & 2.8 & \best{4.5} \\
Miconic & 16 & 45.5 & 58.9 & \best{67.0} & 67.3 & 80.8 & \best{96.0} \\
Rovers & 98 & 0.0 & 0.7 & \best{1.0} & 8.1 & 15.2 & \best{28.6} \\
Satellite & 26 & 3.4 & 8.8 & \best{24.6} & 34.0 & 38.4 & \best{57.9} \\
Sokoban & 56 & 0.7 & 2.0 & \best{4.7} & 14.1 & \best{15.2} & 9.1 \\
Spanner & 15 & 12.0 & 15.4 & \best{16.1} & 22.1 & 21.3 & \best{55.4} \\
Transport & 65 & 2.0 & 4.4 & \best{6.1} & 10.8 & 15.5 & \best{30.0} \\
\midrule
Total (977) & 594 & 11.3 & 15.1 & \best{21.9} & 29.9 & 33.6 & \best{49.4} \\
\bottomrule
\end{tabular}
\captionof{table}{Per-domain Think coverage (\% avg@3) across post-training stages for 7B and 32B, with 7B base-corpus PDDL mentions (\emph{Hits}). Shaded bold marks the best stage per row within each scale (ties co-highlighted; full counts in Appendix~\ref{app:failures}).}
\label{tab:domains}
\end{minipage}
\end{figure}

Even with zero benchmark tasks in training, domain familiarity might predict higher coverage on classic domains frequent in pre-training papers and code. Figure~\ref{fig:exposure} plots final 7B coverage against 7B base-corpus mentions, and Table~\ref{tab:domains} lists both scales. Pre-training frequency fails to predict final Think coverage at either 7B or 32B. The five highest-scoring domains (Miconic, Ferry, Childsnack, Satellite, and Spanner) each appear in only 7 to 26 PDDL mentions in the 7B base corpus, yet reach 55.4\% to 96.0\% at 32B; Ferry is both the rarest domain (7 mentions) and the second easiest (93.6\%). The four most frequently mentioned domains (Blocksworld with 282 mentions plus the sole verbatim domain file, Rovers with 98, Transport with 65, and Sokoban with 56) score far lower at both scales. Those domains also pose harder planning problems; exposure alone does not explain domain coverage.

Comparing 7B and 32B in Table~\ref{tab:domains} points instead to combinatorial structure and capacity bottlenecks. In five domains, 7B Think solves fewer than 7\% of the tasks. In three of these, 32B Think solves roughly a third of the tasks (37.0\% vs.\ 3.7\% in Blocksworld, 30.0\% vs.\ 6.1\% in Transport, and 28.6\% vs.\ 1.0\% in Rovers). In Spanner, RLVR alone more than doubles coverage at 32B (from 21.3\% to 55.4\%). In each of these four domains, the 32B model solves more than three times as many tasks as the 7B model, although neither model received PDDL-specific post-training. By contrast, Sokoban (9.1\%, slipping from 15.2\% at DPO) and Floortile (4.5\%) stay near zero even at 32B. Both require spatial lookahead to avoid irreversible dead ends, a structure that linear token-by-token traces still struggle to search at either scale.

A single-run outcome breakdown at 7B (Appendix~\ref{app:failures}, Figure~\ref{fig:app-failures}) clarifies how remaining attempts fail. The base model fails mainly on instruction following: 83.5\% of its 976 failures (815 of 977 tasks: 602 echoes, 213 with no actions). After SFT, format-only errors stay at most 10 of 977 tasks (1.0\%). Of 7B Think final's 773 failures, 42.6\% are malformed actions violating the in-context domain (329 tasks, 33.7\% of all tasks) and 37.6\% are well-formed plans rejected by VAL (291 tasks, 29.8\%). Instruct models fail mainly on malformed actions. For example, in Ferry, the model sometimes hallucinates an action called \textsc{deboard}. While plausible, the prompt domain defines no such action.

%% file: conclusion.tex
\section{Conclusion}

Our results refute the hypothesis that LLMs \emph{require} benchmark
contamination or PDDL post-training to achieve substantial gains in classical
planning. Auditing an open training pipeline across mid-training, long-context,
and post-training revealed zero IPC 2023 tasks, zero PDDL rows in SFT or RLVR,
and only two non-benchmark PDDL prompts in DPO. Yet general reasoning
post-training raised coverage from 0.0\% to 21.9\% at 7B and from 0.6\% to
49.4\% at 32B, whereas direct-answer post-training without chain-of-thought
solved only 0.4\% at 7B. General reasoning post-training without PDDL data can
unlock substantial PDDL planning capability.

Across post-training stages, coverage grows from SFT through DPO's trace
compression to large further gains from zero-PDDL RLVR, and scales strongly with
model capacity. Per-domain coverage does not follow pre-training mention
frequency; remaining failures concentrate in malformed actions and spatial
dead-end domains such as Sokoban and Floortile.

Studying a single open model family cannot tell us whether proprietary models
trained on IPC benchmarks or PDDL traces. Still, it provides crisp empirical
evidence showing that strong PDDL planning improvements can arise without
specific training. Determining which non-PDDL post-training signals (such as
math, code, or general reasoning traces) drive this transfer is a natural
question for future work.

%% file: appendix-setup.tex
\section{Experimental and Corpus Audit Details}
\label{app:setup}

\paragraph{Evaluated Models.}
We evaluate the public Olmo~3 family \citep{team-olmo-arxiv2025} across two model scales:
\begin{itemize}
\item \emph{7B}: the base model, the Think pipeline (SFT, DPO, intermediate RLVR checkpoints every 400 steps through 1200, and the final checkpoint), and the Instruct pipeline (SFT, DPO, and final RLVR).
\item \emph{32B}: the base model and the Think pipeline (SFT, DPO, intermediate RLVR checkpoints every 400 steps through 2000, and the final Olmo~3.1 checkpoint at step 2300, which extends RLVR from the Olmo~3 32B Think DPO checkpoint over the same prompt mix).
\end{itemize}
Because base models lack a chat template, we apply the corresponding Instruct chat template and stop on standard end-of-turn and end-of-text tokens; Think templates open the reasoning block in the prompt. RL-Zero checkpoints and the shorter Olmo~3 32B RLVR run were not evaluated.

\paragraph{Benchmark, Prompt, and Validation.}
We evaluate all 977 easy training tasks from the IPC 2023 Learning Track \citep{taitler-et-al-aimag2024}: 98 Childsnack, 97 Floortile, 89 Spanner, and 99 in each of the other seven domains. We present each task as one user message containing the instruction below followed by the full domain and problem PDDL:
\begin{quote}
\small
Return only a complete valid plan for this PDDL instance. The plan must be a sequence of actions, one action per line, each written as "(action-name object1 object2 ...)". Even if the plan is very long, generate all actions needed to satisfy the goal.

\texttt{<domain PDDL>}

\texttt{<task PDDL>}
\end{quote}
Inference uses vLLM \citep{kwon-et-al-sosp2023} with batch size 75, temperature 0.6, top-$p$ 0.95, top-$k$ disabled, an 8,192-token prompt limit, and a 32,768-token completion limit, across three independent seeds (0, 1, 2) for both 7B and 32B. For Think models, we parse only text after the closing reasoning tag (\texttt{</think>}). Our extractor keeps every line with a parenthesized action \texttt{(action args)} (allowing optional numbering or bullets), lowercases names, verifies action names and arities against the domain's parameters, and validates well-formed plans with VAL (60\,s timeout) \citep{howey-et-al-ictai2004}.

\paragraph{Corpus Audit Scope.}
For the exhaustive benchmark audit, we streamed and decompressed all mid-training and long-context files at both scales (128,852 files / 350.6M documents at 7B; 201,375 files / 563.1M documents at 32B, 0 failed), as well as the 7B pre-training mix (144,242 files, 4.04B documents, skipping only truncated upload leftovers):
\begin{itemize}
\item \emph{7B mid-training and long-context}: mid-training (71,090 files, 281.1M documents, 163 unique PDDL docs) and long-context extension (57,762 files, 69.5M documents, 81 unique PDDL docs; 0 IPC 2023 tasks, domains, or action schemas).
\item \emph{32B mid-training and long-context}: mid-training (142,249 files, 421.6M documents, 179 unique PDDL docs) and long-context extension (59,126 files, 141.5M documents, 140 unique PDDL docs; 314 distinct combined, including 10 older IPC 2008/2011 files and 3 documents quoting generic textbook actions, 0 IPC 2023 tasks or domains).
\end{itemize}
For post-training, we scanned every string field across all 25 released Olmo~3 post-training datasets (1,082 files, 94.93M rows, including all 10.69M trained rows [9.61M SFT, 610k DPO, 374k RLVR, 99.6k RL-Zero] and the 71.2M-row DPO response pool), verifying row counts against dataset metadata and checking the scanner on planted benchmark items and decoys. Scanning for structural PDDL markers (domain/problem definitions, predicate lists, paired initial/goal blocks, or action definitions) with manual false-positive filtering yields zero IPC 2023 matches across all 25 datasets and only two PDDL prompts in the trained mixes (both shared by 7B and 32B Think DPO): an old ShareGPT Blocksworld request and a Spanish question about a single PDDL expression.

%% file: appendix-tables.tex
\section{Failure Analysis and Complete Tables}
\label{app:failures}

\begin{figure}[t]
\centering
\includegraphics[width=0.68\textwidth]{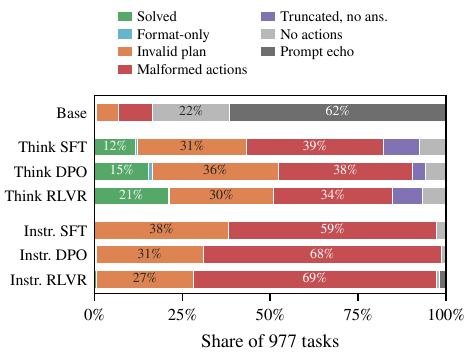}
\caption{Exclusive outcome breakdown for 7B across all 977 tasks (one run per model). \emph{Truncated, no ans.} counts completions hitting 32,768 tokens before \texttt{</think>} (we classify runs truncated after \texttt{</think>} from their partial answer; Table~\ref{tab:app-failures}); \emph{format-only} counts plans solved by a lenient parser; \emph{malformed actions} counts unknown actions, wrong arities, or unknown objects; \emph{invalid plan} counts well-formed sequences rejected by VAL.}
\label{fig:app-failures}
\end{figure}

Figure~\ref{fig:app-failures} and Table~\ref{tab:app-failures} present the full exclusive outcome breakdown for 7B across all 977 tasks (one run per model). Tables~\ref{tab:app-totals}, \ref{tab:app-domains-7b}, and \ref{tab:app-domains-32b} give complete numeric counts for all 7B and 32B stages and 400-step RLVR checkpoints.

\begin{table}[t]
\centering
\small
\setlength{\tabcolsep}{6.0pt}
\begin{tabular}{@{}lrrrr@{}}
\toprule
Model & avg@3 (min--max) & pass@3 & Trunc. & Tok.\,(k) \\
\midrule
7B Base & 0.33 (0--1) & 1 & 389.3 & 13.8 \\
7B Think SFT & 110.33 (104--114) & 204 & 234.7 & 15.5 \\
7B Think DPO & 147.33 (138--153) & 267 & \best{71.0} & 14.3 \\
7B Think RL 400 & 121.00 (119--122) & 215 & 116.7 & 13.9 \\
7B Think RL 800 & 163.67 (163--165) & 283 & 175.7 & 16.1 \\
7B Think RL 1200 & 202.67 (192--211) & 327 & 164.7 & 17.3 \\
7B Think final & \cellcolor{cBest}\textbf{214.33} (204--228) & \best{340} & 157.7 & 17.6 \\
\midrule
7B Instruct SFT & 0.00 (0--0) & 0 & 26.7 & 2.5 \\
7B Instruct DPO & 2.33 (1--3) & 6 & 1.7 & 1.7 \\
7B Instruct final & \cellcolor{cBest}\textbf{4.00} (3--5) & \best{11} & \best{0.0} & 1.7 \\
\midrule
32B Base & 6.00 (6--6) & 18 & 627.7 & 22.6 \\
32B Think SFT & 292.33 (283--301) & 447 & 102.7 & 10.7 \\
32B Think DPO & 328.67 (322--335) & 504 & 47.0 & 12.9 \\
32B Think RL 400 & 371.33 (351--382) & 530 & 67.0 & 12.4 \\
32B Think RL 800 & 409.00 (403--414) & 571 & 50.0 & 12.7 \\
32B Think RL 1200 & 432.00 (426--442) & 590 & \best{14.0} & 11.6 \\
32B Think RL 1600 & 466.00 (465--468) & \best{625} & 16.7 & 12.6 \\
32B Think RL 2000 & 475.33 (465--493) & 622 & 19.7 & 13.7 \\
32B Think final & \cellcolor{cBest}\textbf{483.00} (471--489) & 622 & 21.7 & 14.2 \\
\bottomrule
\end{tabular}
\caption{Full stage totals on the 977 IPC 2023 tasks across three runs for 7B and 32B (avg@3, min--max range, pass@3, mean total 32k truncations, mean completion tokens). Shaded bold cells mark the highest avg@3/pass@3 and lowest truncation within each pipeline.}
\label{tab:app-totals}
\end{table}

\begin{table}[t]
\centering
\footnotesize
\setlength{\tabcolsep}{2.3pt}
\resizebox{\textwidth}{!}{%
\begin{tabular}{@{}lrrccccccc@{}}
\toprule
Domain & $n$ & Hits & Base & SFT & DPO & RL 400 & RL 800 & RL 1200 & Final \\
\midrule
Blocksworld & 99 & 282 & 0 / 0 & 1.67 / 4 & \cellcolor{cBest}\textbf{3.67} / \textbf{6} & 2.00 / 3 & 2.33 / 4 & 2.33 / 5 & \cellcolor{cBest}\textbf{3.67} / \textbf{6} \\
Childsnack & 98 & 14 & 0 / 0 & 15.67 / 34 & 33.33 / 68 & 19.67 / 37 & 28.67 / 59 & \cellcolor{cBest}\textbf{42.00} / \textbf{75} & 37.33 / 69 \\
Ferry & 99 & 7 & 0 / 0 & 30.00 / 59 & 22.33 / 47 & 27.67 / 53 & 44.33 / 75 & 53.00 / 83 & \cellcolor{cBest}\textbf{55.33} / \textbf{85} \\
Floortile & 97 & 15 & 0 / 0 & \cellcolor{cBest}\textbf{1.33} / \textbf{3} & 0.33 / 1 & 0.67 / 1 & 1.00 / 1 & 1.00 / 2 & \cellcolor{cBest}\textbf{1.33} / \textbf{3} \\
Miconic & 99 & 16 & 0.33 / 1 & 45.00 / 72 & 58.33 / 88 & 47.33 / 74 & 53.33 / 77 & \cellcolor{cBest}64.33 / \textbf{89} & \cellcolor{cBest}\textbf{66.33} / \textbf{89} \\
Rovers & 99 & 98 & 0 / 0 & 0 / 0 & 0.67 / 2 & 0.67 / 2 & 0.67 / 2 & \cellcolor{cBest}\textbf{1.33} / \textbf{3} & \cellcolor{cBest}1.00 / \textbf{3} \\
Satellite & 99 & 26 & 0 / 0 & 3.33 / 9 & 8.67 / 21 & 6.67 / 18 & 11.33 / 26 & 18.67 / 31 & \cellcolor{cBest}\textbf{24.33} / \textbf{42} \\
Sokoban & 99 & 56 & 0 / 0 & 0.67 / 2 & 2.00 / 5 & 1.33 / 4 & 3.00 / 8 & 2.00 / 5 & \cellcolor{cBest}\textbf{4.67} / \textbf{9} \\
Spanner & 89 & 15 & 0 / 0 & 10.67 / 16 & 13.67 / 20 & 12.67 / 17 & 14.33 / 20 & \cellcolor{cBest}\textbf{15.33} / \textbf{28} & 14.33 / 23 \\
Transport & 99 & 65 & 0 / 0 & 2.00 / 5 & 4.33 / 9 & 2.33 / 6 & \cellcolor{cBest}4.67 / \textbf{11} & 2.67 / 6 & \cellcolor{cBest}\textbf{6.00} / \textbf{11} \\
\midrule
Total & 977 & 594 & 0.33 / 1 & 110.33 / 204 & 147.33 / 267 & 121.00 / 215 & 163.67 / 283 & 202.67 / 327 & \cellcolor{cBest}\textbf{214.33} / \textbf{340} \\
\bottomrule
\end{tabular}%
}
\caption{7B Think per-domain coverage (\emph{avg@3 / pass@3}), task count $n$, and 7B base-corpus PDDL mentions (\emph{Hits}; 567 pre + 16 mid + 11 long-context). Shaded bold cells mark the best avg@3 and/or pass@3 per row (ties co-highlighted).}
\label{tab:app-domains-7b}
\end{table}

\begin{table}[t]
\centering
\footnotesize
\setlength{\tabcolsep}{3.0pt}
\begin{tabular}{@{}lrrrrrrrrrr@{}}
\toprule
Domain & $n$ & Base & SFT & DPO & RL 400 & RL 800 & RL 1200 & RL 1600 & RL 2000 & Final \\
\midrule
Blocksworld & 99 & 0.0 & 16.3 & 26.0 & 27.0 & 34.0 & 32.7 & \best{40.3} & 34.3 & 36.7 \\
Childsnack & 98 & 2.0 & 58.0 & 46.7 & 52.0 & 57.7 & 74.7 & 77.0 & 77.3 & \best{80.7} \\
Ferry & 99 & 2.7 & 63.0 & 71.0 & 79.0 & 79.3 & 79.3 & 86.0 & 88.7 & \best{92.7} \\
Floortile & 97 & 0.0 & 2.3 & 2.7 & 3.0 & 3.7 & \best{5.3} & 5.0 & \best{5.3} & 4.3 \\
Miconic & 99 & 1.0 & 66.7 & 80.0 & 85.3 & 92.0 & 91.0 & 91.7 & \best{97.0} & 95.0 \\
Rovers & 99 & 0.0 & 8.0 & 15.0 & 19.0 & 22.7 & 25.3 & \best{30.3} & 28.0 & 28.3 \\
Satellite & 99 & 0.0 & 33.7 & 38.0 & 44.3 & 50.3 & 45.0 & 53.7 & 50.0 & \best{57.3} \\
Sokoban & 99 & 0.0 & 14.0 & 15.0 & \best{19.3} & 16.7 & 18.0 & 15.3 & 12.7 & 9.0 \\
Spanner & 89 & 0.3 & 19.7 & 19.0 & 18.0 & 26.3 & 34.3 & 35.0 & 46.3 & \best{49.3} \\
Transport & 99 & 0.0 & 10.7 & 15.3 & 24.3 & 26.3 & 26.3 & 31.7 & \best{35.7} & 29.7 \\
\midrule
Total (avg@3) & 977 & 6.0 & 292.3 & 328.7 & 371.3 & 409.0 & 432.0 & 466.0 & 475.3 & \best{483.0} \\
Total (pass@3) & 977 & 18 & 447 & 504 & 530 & 571 & 590 & \best{625} & 622 & 622 \\
Truncated & 977 & 627.7 & 102.7 & 47.0 & 67.0 & 50.0 & \best{14.0} & 16.7 & 19.7 & 21.7 \\
\bottomrule
\end{tabular}
\caption{32B Think (Olmo 3.1) three-run per-domain avg@3, task count $n$, total avg@3, total pass@3, and mean 32k truncations across all stages and 400-step RLVR checkpoints (977 tasks). Shaded bold cells mark the highest solved count (and lowest truncation) per row (ties co-highlighted).}
\label{tab:app-domains-32b}
\end{table}

\begin{table}[t]
\centering
\footnotesize
\setlength{\tabcolsep}{3.4pt}
\begin{tabular}{@{}lrrrrrrr@{}}
\toprule
Outcome & Base & Think SFT & Think DPO & Think final & Instr.\ SFT & Instr.\ DPO & Instr.\ final \\
\midrule
Solved (strict parser) & 1 & 113 & 151 & \best{204} & 0 & 3 & \best{5} \\
Format-only (lenient parser solves) & 3 & 6 & 10 & 3 & 0 & 1 & 1 \\
Truncated, no answer & 0 & 102 & 36 & 83 & 0 & 0 & 0 \\
Echoes prompt or system text & 602 & 0 & 1 & 0 & 0 & 2 & 18 \\
No actions extracted & 213 & 73 & 56 & 67 & 26 & 11 & 10 \\
Malformed actions (vocab) & 96 & 379 & 374 & 329 & 579 & 662 & 675 \\
Invalid plan (VAL rejects) & 62 & 304 & 349 & 291 & 372 & 298 & 268 \\
\bottomrule
\end{tabular}
\caption{7B exclusive outcome counts across all 977 tasks (one run per model). Shaded bold cells mark the highest solved count per pipeline. \emph{Truncated, no answer} counts completions exhausting the 32,768-token budget before closing \texttt{</think>} (empty post-\texttt{</think>} answer). Remaining 32k-truncated Think samples (126 of 228 for SFT, 26 of 62 for DPO, 71 of 154 for final; none solved) closed \texttt{</think>} and hit the budget while writing long, often repetitive answers; we classify them from that partial answer under \emph{no actions}, \emph{malformed actions}, or \emph{invalid plan}. Base truncated runs (403) contain prompt echoes or non-action text, so we classify them under those categories.}
\label{tab:app-failures}
\end{table}

%% file: main.bbl
\begin{thebibliography}{31}
\providecommand{\natexlab}[1]{#1}
\providecommand{\url}[1]{\texttt{#1}}
\expandafter\ifx\csname urlstyle\endcsname\relax
  \providecommand{\doi}[1]{doi: #1}\else
  \providecommand{\doi}{doi: \begingroup \urlstyle{rm}\Url}\fi

\bibitem[Bohnet et~al.(2024)Bohnet, Nova, Parisi, Swersky, Goshvadi, Dai,
  Schuurmans, Fiedel, and Sedghi]{bohnet-et-al-arxiv2024}
Bernd Bohnet, Azade Nova, Aaron~T. Parisi, Kevin Swersky, Katayoon Goshvadi,
  Hanjun Dai, Dale Schuurmans, Noah Fiedel, and Hanie Sedghi.
\newblock Exploring and benchmarking the planning capabilities of large
  language models.
\newblock arXiv:2406.13094 [cs.AI], 2024.

\bibitem[Corr{\^e}a et~al.(2025{\natexlab{a}})Corr{\^e}a, Pereira, and
  Seipp]{correa-et-al-arxiv2025}
Augusto~B. Corr{\^e}a, Andr{\'e}~G. Pereira, and Jendrik Seipp.
\newblock Frontier large language models rival state-of-the-art planners.
\newblock arXiv:2511.09378 [cs.AI], 2025{\natexlab{a}}.

\bibitem[Corr{\^e}a et~al.(2025{\natexlab{b}})Corr{\^e}a, Pereira, and
  Seipp]{correa-et-al-neurips2025}
Augusto~B. Corr{\^e}a, Andr{\'e}~G. Pereira, and Jendrik Seipp.
\newblock Classical planning with {LLM}-generated heuristics: Challenging the
  state of the art with {Python} code.
\newblock In \emph{Proc.\ NeurIPS 2025}, pages 42070--42108,
  2025{\natexlab{b}}.

\bibitem[{DeepSeek-AI}(2025)]{deepseek-ai-arxiv2025}
{DeepSeek-AI}.
\newblock {DeepSeek-R1}: Incentivizing reasoning capability in {LLMs} via
  reinforcement learning.
\newblock arXiv:2501.12948 [cs.CL], 2025.

\bibitem[Haslum et~al.(2019)Haslum, Lipovetzky, Magazzeni, and
  Muise]{haslum-et-al-2019}
Patrik Haslum, Nir Lipovetzky, Daniele Magazzeni, and Christian Muise.
\newblock \emph{An Introduction to the Planning Domain Definition Language},
  volume~13 of \emph{Synthesis Lectures on Artificial Intelligence and Machine
  Learning}.
\newblock Morgan \& Claypool, 2019.

\bibitem[Howey et~al.(2004)Howey, Long, and Fox]{howey-et-al-ictai2004}
Richard Howey, Derek Long, and Maria Fox.
\newblock {VAL}: {Automatic} plan validation, continuous effects and mixed
  initiative planning using {PDDL}.
\newblock In \emph{Proc.\ ICTAI 2004}, pages 294--301, 2004.

\bibitem[Hu et~al.(2025)Hu, Chen, Zou, Lei, Chen, Li, Mu, Zhang, Shao, and
  Luo]{hu-et-al-arxiv2025}
Mengkang Hu, Tianxing Chen, Yude Zou, Yuheng Lei, Qiguang Chen, Ming Li, Yao
  Mu, Hongyuan Zhang, Wenqi Shao, and Ping Luo.
\newblock {Text2World}: Benchmarking large language models for symbolic world
  model generation.
\newblock arXiv:2502.13092 [cs.CL], 2025.

\bibitem[Kambhampati(2024)]{kambhampati-arxiv2024}
Subbarao Kambhampati.
\newblock Can large language models reason and plan?
\newblock arXiv:2403.04121 [cs.AI], 2024.

\bibitem[Kambhampati et~al.(2024)Kambhampati, Valmeekam, Guan, Verma, Stechly,
  Bhambri, Saldyt, and Murthy]{kambhampati-et-al-icml2024}
Subbarao Kambhampati, Karthik Valmeekam, Lin Guan, Mudit Verma, Kaya Stechly,
  Siddhant Bhambri, Lucas~Paul Saldyt, and Anil~B. Murthy.
\newblock Position: {LLMs} can't plan, but can help planning in {LLM-Modulo}
  frameworks.
\newblock In \emph{Proc.\ ICML 2024}, pages 22895--22907, 2024.

\bibitem[Kambhampati et~al.(2025)Kambhampati, Valmeekam, Bhambri, Palod,
  Saldyt, Stechly, Samineni, Kalwar, and Biswas]{kambhampati-et-al-arxiv2025}
Subbarao Kambhampati, Karthik Valmeekam, Siddhant Bhambri, Vardhan Palod, Lucas
  Saldyt, Kaya Stechly, Soumya~Rani Samineni, Durgesh Kalwar, and Upasana
  Biswas.
\newblock Position: Stop anthropomorphizing intermediate tokens as
  reasoning/thinking traces!
\newblock arXiv:2504.09762 [cs.AI], 2025.

\bibitem[Katz et~al.(2025)Katz, Kokel, Muise, Sohrabi, and
  Sreedharan]{katz-et-al-arxiv2025}
Michael Katz, Harsha Kokel, Christian Muise, Shirin Sohrabi, and Sarath
  Sreedharan.
\newblock Make planning research rigorous again!
\newblock arXiv:2505.21674 [cs.AI], 2025.

\bibitem[Katz et~al.(2026)Katz, Kokel, Srinivas, and
  Sohrabi]{katz-et-al-blog2026}
Michael Katz, Harsha Kokel, Kavitha Srinivas, and Shirin Sohrabi.
\newblock Planning in the {LLM} era: Build the planner, not just the plan.
\newblock Blog post,
  \url{https://michael-katz-ai.github.io/blogs/planning-in-the-llm-era/},
  September 2026.

\bibitem[Kwon et~al.(2023)Kwon, Li, Zhuang, Sheng, Zheng, Yu, Gonzalez, Zhang,
  and Stoica]{kwon-et-al-sosp2023}
Woosuk Kwon, Zhuohan Li, Siyuan Zhuang, Ying Sheng, Lianmin Zheng, Cody~Hao Yu,
  Joseph~E. Gonzalez, Hao Zhang, and Ion Stoica.
\newblock Efficient memory management for large language model serving with
  {PagedAttention}.
\newblock In \emph{Proceedings of the 29th Symposium on Operating Systems
  Principles ({SOSP} 2023)}, pages 611--626, 2023.

\bibitem[Lambert et~al.(2024)Lambert, Morrison, Pyatkin, Huang, Ivison,
  Brahman, Miranda, Liu, Dziri, Lyu, Gu, Malik, Graf, Hwang, Yang, {Le Bras},
  Tafjord, Wilhelm, Soldaini, Smith, Wang, Dasigi, and
  Hajishirzi]{lambert-et-al-arxiv2024}
Nathan Lambert, Jacob Morrison, Valentina Pyatkin, Shengyi Huang, Hamish
  Ivison, Faeze Brahman, Lester James~V. Miranda, Alisa Liu, Nouha Dziri, Shane
  Lyu, Yuling Gu, Saumya Malik, Victoria Graf, Jena~D. Hwang, Jiangjiang Yang,
  Ronan {Le Bras}, Oyvind Tafjord, Chris Wilhelm, Luca Soldaini, Noah~A. Smith,
  Yizhong Wang, Pradeep Dasigi, and Hannaneh Hajishirzi.
\newblock {T{\"u}lu} 3: Pushing frontiers in open language model post-training.
\newblock arXiv:2411.15124 [cs.CL], 2024.

\bibitem[Lehnert et~al.(2024)Lehnert, Sukhbaatar, Su, Zheng, McVay, Rabbat, and
  Tian]{lehnert-et-al-arxiv2024}
Lucas Lehnert, Sainbayar Sukhbaatar, DiJia Su, Qinqing Zheng, Paul McVay,
  Michael Rabbat, and Yuandong Tian.
\newblock Beyond {A*}: Better planning with transformers via search dynamics
  bootstrapping.
\newblock arXiv:2402.14083 [cs.AI], 2024.

\bibitem[McDermott et~al.(1998)McDermott, Ghallab, Howe, Knoblock, Ram, Veloso,
  Weld, and Wilkins]{mcdermott-et-al-tr1998}
Drew McDermott, Malik Ghallab, Adele Howe, Craig Knoblock, Ashwin Ram, Manuela
  Veloso, Daniel Weld, and David Wilkins.
\newblock {PDDL} -- {The} {Planning} {Domain} {Definition} {Language} --
  {Version} 1.2.
\newblock Technical Report CVC TR-98-003/DCS TR-1165, Yale Center for
  Computational Vision and Control, Yale University, 1998.

\bibitem[Mozer et~al.(2026)Mozer, Siddiqui, and Liu]{mozer-et-al-arxiv2026}
Michael~C. Mozer, Shoaib~Ahmed Siddiqui, and Rosanne Liu.
\newblock The topological trouble with transformers.
\newblock arXiv:2604.17121 [cs.LG], 2026.

\bibitem[Ouyang et~al.(2022)Ouyang, Wu, Jiang, Almeida, Wainwright, Mishkin,
  Zhang, Agarwal, Slama, Ray, Schulman, Hilton, Kelton, Miller, Simens, Askell,
  Welinder, Christiano, Leike, and Lowe]{ouyang-et-al-neurips2022}
Long Ouyang, Jeff Wu, Xu~Jiang, Diogo Almeida, Carroll~L. Wainwright, Pamela
  Mishkin, Chong Zhang, Sandhini Agarwal, Katarina Slama, Alex Ray, John
  Schulman, Jacob Hilton, Fraser Kelton, Luke Miller, Maddie Simens, Amanda
  Askell, Peter Welinder, Paul~F. Christiano, Jan Leike, and Ryan Lowe.
\newblock Training language models to follow instructions with human feedback.
\newblock In \emph{Proc.\ NeurIPS 2022}, pages 27730--27744, 2022.

\bibitem[Pallagani et~al.(2022)Pallagani, Muppasani, Murugesan, Rossi, Horesh,
  Srivastava, Fabiano, and Loreggia]{pallagani-et-al-arxiv2022}
Vishal Pallagani, Bharath Muppasani, Keerthiram Murugesan, Francesca Rossi,
  Lior Horesh, Biplav Srivastava, Francesco Fabiano, and Andrea Loreggia.
\newblock {Plansformer}: Generating symbolic plans using transformers.
\newblock arXiv:2212.08681 [cs.AI], 2022.

\bibitem[Rafailov et~al.(2023)Rafailov, Sharma, Mitchell, Manning, Ermon, and
  Finn]{rafailov-et-al-neurips2023}
Rafael Rafailov, Archit Sharma, Eric Mitchell, Christopher~D. Manning, Stefano
  Ermon, and Chelsea Finn.
\newblock Direct preference optimization: Your language model is secretly a
  reward model.
\newblock In \emph{Proc.\ NeurIPS 2023}, pages 53728--53741, 2023.

\bibitem[Stein et~al.(2025)Stein, Fi{\v{s}}er, Hoffmann, and
  Koller]{stein-et-al-icaps2025}
Katharina Stein, Daniel Fi{\v{s}}er, J{\"o}rg Hoffmann, and Alexander Koller.
\newblock Automating the generation of prompts for {LLM}-based action choice in
  {PDDL} planning.
\newblock In \emph{Proc.\ ICAPS 2025}, pages 250--259, 2025.

\bibitem[Stein et~al.(2026)Stein, Hodel, Fi{\v{s}}er, Hoffmann, Katz, and
  Koller]{stein-et-al-icaps2026}
Katharina Stein, Nils Hodel, Daniel Fi{\v{s}}er, J{\"o}rg Hoffmann, Michael
  Katz, and Alexander Koller.
\newblock Improved generalized planning with {LLMs} through strategy refinement
  and reflection.
\newblock In \emph{Proc.\ ICAPS 2026}, pages 677--686, 2026.

\bibitem[Taitler et~al.(2024)Taitler, Alford, Espasa, Behnke, Fi{\v{s}}er,
  Gimelfarb, Pommerening, Sanner, Scala, Schreiber, Segovia-Aguas, and
  Seipp]{taitler-et-al-aimag2024}
Ayal Taitler, Ron Alford, Joan Espasa, Gregor Behnke, Daniel Fi{\v{s}}er,
  Michael Gimelfarb, Florian Pommerening, Scott Sanner, Enrico Scala, Dominik
  Schreiber, Javier Segovia-Aguas, and Jendrik Seipp.
\newblock The 2023 {International Planning Competition}.
\newblock \emph{AI Magazine}, 45\penalty0 (2):\penalty0 280--296, 2024.
\newblock \doi{10.1002/aaai.12169}.

\bibitem[{Team Olmo}(2025)]{team-olmo-arxiv2025}
{Team Olmo}.
\newblock {Olmo} 3.
\newblock arXiv:2512.13961 [cs.CL], 2025.

\bibitem[Valmeekam et~al.(2023{\natexlab{a}})Valmeekam, Marquez, Olmo,
  Sreedharan, and Kambhampati]{valmeekam-et-al-neurips2023datasets}
Karthik Valmeekam, Matthew Marquez, Alberto Olmo, Sarath Sreedharan, and
  Subbarao Kambhampati.
\newblock {PlanBench}: An extensible benchmark for evaluating large language
  models on planning and reasoning about change.
\newblock In \emph{Proc.\ NeurIPS 2023}, pages 38975--38987,
  2023{\natexlab{a}}.

\bibitem[Valmeekam et~al.(2023{\natexlab{b}})Valmeekam, Marquez, Sreedharan,
  and Kambhampati]{valmeekam-et-al-neurips2023}
Karthik Valmeekam, Matthew Marquez, Sarath Sreedharan, and Subbarao
  Kambhampati.
\newblock On the planning abilities of large language models -- {A} critical
  investigation.
\newblock In \emph{Proc.\ NeurIPS 2023}, pages 75993--76005,
  2023{\natexlab{b}}.

\bibitem[Valmeekam et~al.(2024{\natexlab{a}})Valmeekam, Stechly, Gundawar, and
  Kambhampati]{valmeekam-et-al-arxiv2024b}
Karthik Valmeekam, Kaya Stechly, Atharva Gundawar, and Subbarao Kambhampati.
\newblock Planning in strawberry fields: Evaluating and improving the planning
  and scheduling capabilities of {LRM} {o1}.
\newblock arXiv:2410.02162 [cs.AI], 2024{\natexlab{a}}.

\bibitem[Valmeekam et~al.(2024{\natexlab{b}})Valmeekam, Stechly, and
  Kambhampati]{valmeekam-et-al-arxiv2024}
Karthik Valmeekam, Kaya Stechly, and Subbarao Kambhampati.
\newblock {LLMs} still can't plan; can {LRMs}? a preliminary evaluation of
  {OpenAI's} {o1} on {PlanBench}.
\newblock arXiv:2409.13373 [cs.AI], 2024{\natexlab{b}}.

\bibitem[Vaswani et~al.(2017)Vaswani, Shazeer, Parmar, Uszkoreit, Jones, Gomez,
  Kaiser, and Polosukhin]{vaswani-et-al-nips2017}
Ashish Vaswani, Noam Shazeer, Niki Parmar, Jakob Uszkoreit, Llion Jones,
  Aidan~N. Gomez, {\L}ukasz Kaiser, and Illia Polosukhin.
\newblock Attention is all you need.
\newblock In \emph{Proc.\ NIPS 2017}, pages 5998--6008, 2017.

\bibitem[Verma et~al.(2025)Verma, La, Favier, Mishra, and
  Shah]{verma-et-al-arxiv2025}
Pulkit Verma, Ngoc La, Anthony Favier, Swaroop Mishra, and Julie~A. Shah.
\newblock Teaching {LLMs} to plan: Logical chain-of-thought instruction tuning
  for symbolic planning.
\newblock arXiv:2509.13351 [cs.AI], 2025.

\bibitem[Wei et~al.(2022)Wei, Wang, Schuurmans, Bosma, Ichter, Xia, Chi, Le,
  and Zhou]{wei-et-al-neurips2022}
Jason Wei, Xuezhi Wang, Dale Schuurmans, Maarten Bosma, Brian Ichter, Fei Xia,
  Ed~H. Chi, Quoc~V. Le, and Denny Zhou.
\newblock Chain-of-thought prompting elicits reasoning in large language
  models.
\newblock In \emph{Proc.\ NeurIPS 2022}, pages 24824--24837, 2022.

\end{thebibliography}
